\pdfoutput=1
\documentclass[sigplan,nonacm]{acmart}
\setcopyright{none}
\renewcommand\footnotetextcopyrightpermission[1]{}
\setcitestyle{authoryear,round,aysep={,},yysep={;},notesep={, }}
\usepackage[english]{babel}
\usepackage{placeins}
\usepackage{float}
\usepackage{algorithm}
\usepackage{algpseudocode}
\usepackage{enumitem}

\makeatletter
\algnewcommand{\LongState}[1]{%
  \State\parbox[t]{\dimexpr\linewidth-\ALG@thistlm-1em\relax}{%
    \raggedright #1\strut}%
}
\makeatother

\makeatletter
\newenvironment{breakablealgorithm}
  {% \begin{breakablealgorithm}
    \begin{center}
      \refstepcounter{algorithm}%
      \hrule height.8pt depth0pt \kern2pt%
      \renewcommand{\caption}[2][\relax]{%
        {\raggedright\textbf{\fname@algorithm~\thealgorithm} ##2\par}%
        \ifx\relax##1\relax
          \addcontentsline{loa}{algorithm}{\protect\numberline{\thealgorithm}##2}%
        \else
          \addcontentsline{loa}{algorithm}{\protect\numberline{\thealgorithm}##1}%
        \fi
        \kern2pt\hrule\kern2pt
      }
  }
  {% \end{breakablealgorithm}
      \kern2pt\hrule\relax
    \end{center}
  }
\providecommand{\fname@algorithm}{Algorithm}
\makeatother

\usepackage{tikz}
\usetikzlibrary{positioning,fit,backgrounds,calc}

\usepackage{mdframed}
\mdfdefinestyle{layerbox}{%
  linewidth=0.5pt,
  linecolor=black,
  topline=true, bottomline=true, leftline=true, rightline=true,
  roundcorner=0pt,
  innertopmargin=5pt,
  innerbottommargin=5pt,
  innerleftmargin=3pt,
  innerrightmargin=3pt,
  skipabove=8pt,
  skipbelow=8pt,
  splittopskip=8pt,
  splitbottomskip=4pt,
  nobreak=false,
}

\title{SELAS: Self-Evolving Legal Agent System}

\author{Mengbing Wang}
\affiliation{%
  \institution{Northeastern University}
  \department{College of Engineering}
  \city{Boston}
  \state{MA}
  \country{USA}
}
\email{wang.mengb@northeastern.edu}

\author{Lei Lu}
\orcid{0000-0002-0482-8994}
\affiliation{%
  \institution{Amazon}
  \state{WA}
  \country{USA}
}

\author{Qihao Qin}
\affiliation{%
  \institution{California Institute of Advanced Management}
  \country{USA}
}

\author{Xiaokun Chen}
\orcid{0009-0003-2242-6432}
\affiliation{%
  \institution{Stanford University}
  \country{USA}
}

\begin{document}
\begin{abstract}
Legal agents with lawyer-authored skills, typically is static, requiring substantial manual effort to design and update, limiting their ability to adapt to new queries. To address this limitation, we propose \textbf{SELAS} (\textbf{S}elf-\textbf{E}volving \textbf{L}egal \textbf{A}gent \textbf{S}ystem) that iteratively refine main agent skills by diagnosing failures against ground-truth feedback and distilling generalizable heuristics, enabling continuous improvement. A meta-reasoning agent refines main agent's skills through self-evolution driven by user feedback, adapting its workflow and reasoning traces. Experiments on Swiss legal Dataset LEXam shows that the method significantly improves performance, increasing recall from 0.262 to 0.452 and F1 from 0.161 to 0.349). These results demonstrate that our self-evolving skills law agents can autonomously acquire and refine domain-specific reasoning skills with minimal initial supervision, enabling continuous improvement through experience-driven adaptation.
\end{abstract}


\maketitle

\section{Introduction}

Large Language Model (LLM) agents are increasingly deployed to perform
specialized tasks beyond their primary training domains, often relying
on structured skills~\citep{anthropic2025agentskills, xu2026agentskills}
to ensure reliable and accurate execution. Recent benchmarking efforts
have begun to systematically evaluate how such skills support
generalist agent behavior across diverse
tasks~\citep{li2026skillsbench, li2026clawsbench}. This paradigm is
particularly critical in the legal domain, where tasks require strict
factual grounding, precise interpretation of complex statutes, and
frequent interaction with external knowledge sources such as case law
and legal databases. To achieve such capabilities, existing legal
agents typically depend on hand-crafted, lawyer-authored skill sets
that encode expert-designed workflows, mimicking human legal reasoning
processes; however, these skills are inherently static and require
substantial, continuous expert effort to design, maintain, and update,
limiting scalability and adaptability as legal knowledge evolves.

We alternatively ask whether the LLM itself can do the maintenance work: given a base skill template and minimal amount of annotated data, can an agent do self evolve by continously interacting with the environtment to learn everything by itself? To do this, we propose a meta-skill to perform gap analysis on each run, distill each missed citation into a candidate \emph{lesson}--a factual trigger plus a reasoning step, stripped of identifying details---and integrate accepted lessons into the prose of the base skill. Two safeguards prevent the loop from collapsing into memorization: a \emph{lesson reviewer} sub-agent enforces non-leakage and generalizability before any lesson reaches the editor, and a clean-context \emph{verifier} re-runs the edited skill on the same row in a fresh sub-agent to confirm the gain is genuine.

On Swiss legal queries spanning criminal procedure, social insurance, family, contract, and property law, the loop raises statute recall from 0.262 to 0.452 and F1 from 0.161 to 0.349 while reducing spurious citations; on case-law retrieval it lifts recall from 0.235 to 0.882. We contribute (i) a self-evolving skill framework that converts execution feedback into editable prose, treating the skill itself as the learnable artifact; (ii) a two-agent gatekeeping mechanism that distinguishes generalizable heuristics from memorized gold; and (iii) an empirical demonstration that LLM agents can autonomously acquire and refine domain-specific reasoning skills with minimal initial supervision.

\section{Related Work}
\subsection{Evolving Agent Skills}
Agent skills have emerged as a central abstraction for building reusable and modular AI capabilities. Anthropic introduced skills as encapsulated procedures that enable agents to reliably reuse structured behaviors across tasks \citep{anthropic2025agentskills}. Building on this foundation, evaluation has become critical: SkillsBench provides one of the first systematic benchmarks across domains with deterministic verification \citep{li2026skillsbench}, while broader frameworks such as AgentSkillOS and SkillNet extend evaluation to ecosystem-scale settings with multi-dimensional criteria including executability and completeness \citep{li2026agentskillos, liang2026skillnet}. Beyond benchmarking, a growing line of work focuses on evolving skills through experience. SAGE trains agents over related task sequences with skill-aware rewards \citep{wang2025sage}, and SkillRL advances this direction by enabling recursive skill discovery and hierarchical skill libraries \citep{xia2026skillrl}. Together, these efforts highlight a shift from defining skills to rigorously evaluating and continuously improving them.

Recent research on LLM agents increasingly focuses on skill abstraction, continual learning, and adaptive tool use. SkillCraft shows that agents benefit from composing reusable skills built from tool interactions, improving both efficiency and task success~\citep{chen2026skillcraft}. Similarly, EvoTest enables test-time self-improvement through evolutionary optimization of agent behaviors without parameter updates~\citep{he2026evotest}. Expanding the conceptual scope, a systematic overview highlights that future systems must move beyond isolated tool calls toward structured, reusable competencies~\citep{jiang2026sok}. In parallel, test-time tool evolution allows agents to dynamically adapt their toolsets for complex reasoning tasks~\citep{lu2026beyond}. Complementing these approaches, trajectory-based refinement methods extract reusable expertise for continual improvement~\citep{qiu2026autorefine}. Finally, lifelong learning via skill self-evolution frames agent development as an iterative accumulation of experience-driven capabilities~\citep{yang2026autoskill}. Domain-specific multi-agent systems have been developed for clinical decision support~\citep{qian2026medmaslab}. Together, these works position skill abstraction and continual adaptation as central to next-generation agentic systems.

\subsection{Legal Agents}
Legal AI requires precision, but most models rely on costly post-training to approximate it. Systems like SyLeR~\citep{zhang2025syler} map legal rules to facts, Legal Delta~\citep{dai2025legaldelta} distills reasoning from larger models, and LexPam trains smaller models efficiently on complex legal tasks~\citep{zhang2025lexpam}. Despite these advances, these systems rely on static internal knowledge and often hallucinate when information is missing, underscoring the need for dynamic fact retrieval instead of memorization. LRAS addresses this by introducing agentic search, enabling models to detect knowledge gaps and query external sources~\citep{zhou2026lras}.

However, these approaches depend heavily on human-annotated data and fail to efficiently transfer expert knowledge into models, whereas our method uses an agent harness that learns from structured skill templates and continuously self-evolves through execution.

\section{Methods}
\label{sec:method}

\subsection{Problem Formulation}
\label{sec:task}
Given a natural-language legal query $q$ describing a user's legal situation, the system aims to identify the legal topics, statutes, and precedent cases relevant for resolving the query. The system outputs a set of topics
\[
\hat{P}(q) = \{\tau_i\}_{i=1}^{n}, \quad \tau_i = (\ell_i, k_i, S_i, C_i),
\]
where $\ell_i \in \mathcal{L} = \{\textsc{const}, \textsc{proc}, \textsc{subst}, \textsc{prac}\}$ denotes the legal layer, $k_i$ is a set of keywords characterizing the topic, $S_i$ a set of relevant statute articles, and $C_i$ a set of relevant precedent cases.

The layer is ordered in logic: first jurisdiction, then legal authority holder, then layer-based issue split.
\subsection{System Overview}

\begin{figure*}[t]
    \centering
    \includegraphics[width=\linewidth]{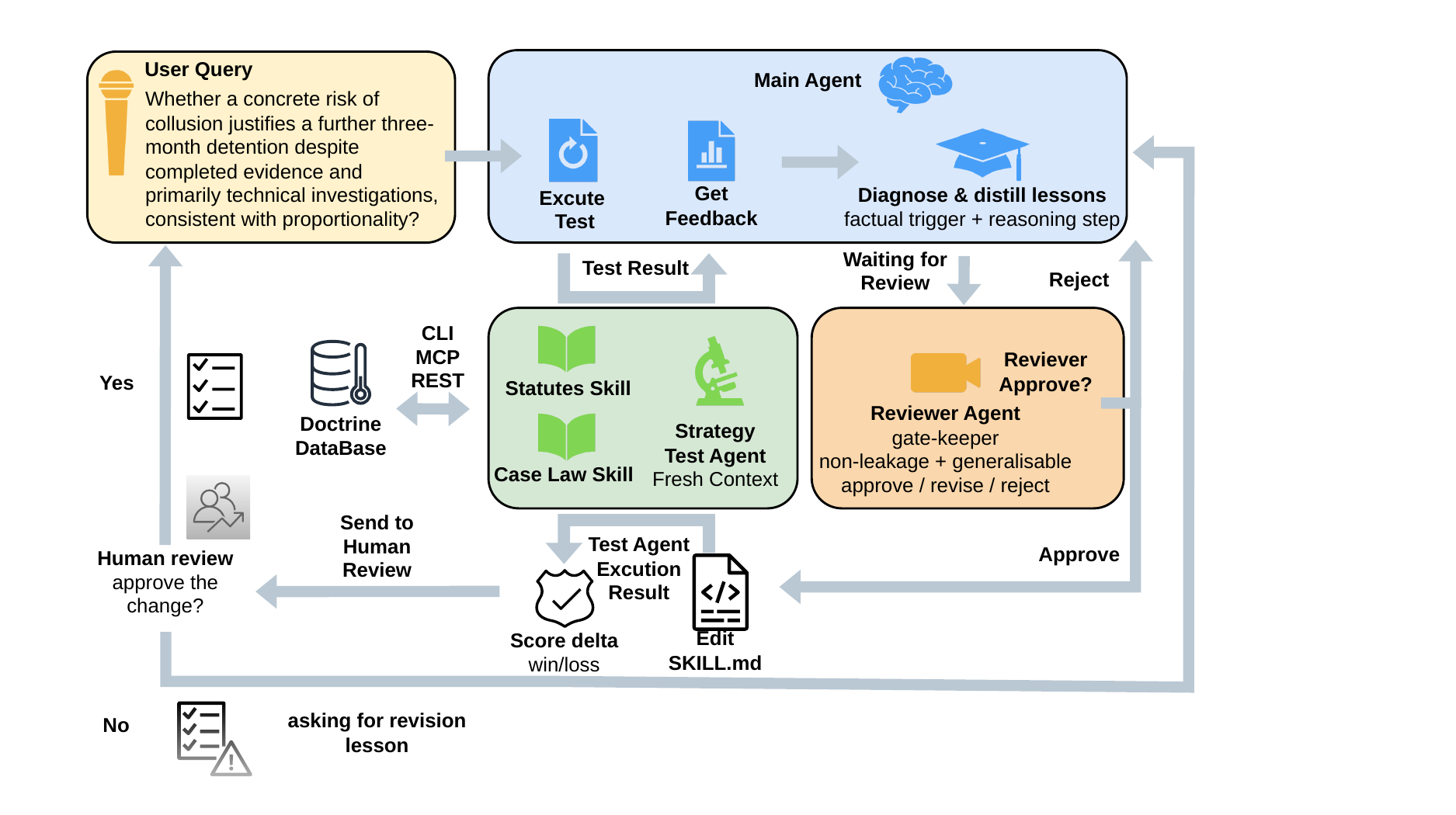}
    \caption{Agentic Workflow Diagram}
\end{figure*}

The system has two persistent artifacts: a base skill, and an auxiliary skill evolving module that evolves the base skill between rounds. 

\textbf{Statutes Skill} The base skill instructs the agent to partition $q$ into independent topics $\tau_i$ distributed across multiple layers $\ell_i$, from prior jurisdiction to legal authority structure, then source hierarchy and topic and keywords directly related to the issue. The goal is to output classes of provisions a competent researcher must consult before the substantive test can even be stated.

\begin{enumerate}
  \item \textbf{Constitutional and convention foundations}
    (BV, EMRK, UNO-Pakt~II);
  \item \textbf{Procedural framework} (which authority decides, how the decision is reviewed);
  \item \textbf{Substantive conditions} (the legal test on the merits);
  \item \textbf{Practical consequences} (costs, legal aid, enforcement).
\end{enumerate}

Each layer $\ell_i$ has its own Markdown file containing reasoning heuristics local to that layer.

\textbf{Case Law Skill} Case law extraction is to take the input of statute topics and keywords and use a searching and citation graph transversal algorithm to find precedent case laws.

\textbf{Reviewer Agent} A trivial way to maximize recall on the validation row would be to memorize the missed article into \texttt{SKILL.md}. We block this with an independent gatekeeper subagent, \texttt{lesson-reviewer}. Each candidate lesson is checked against two tests:
\begin{itemize}
  \item \textbf{Non-leakage.} The lesson must not name a specific
    article, BGE, or fact pattern unique to the current row's gold
    citations.
  \item \textbf{Generalisability.} The lesson must encode a factual
    trigger plus a reasoning step that plausibly fires on unseen
    queries.
\end{itemize}

The reviewer returns \texttt{approve}, \texttt{revise} (with a
suggested rewrite), or \texttt{reject}. Only the resulting
\emph{accepted list} is permitted to reach the editor.

\textbf{Strategy Test Agent} Then edit with the Edit tool: enriching layer
descriptions, appending heuristics under a
Reasoning Heuristics section, or extending domain
vocabulary. Existing content is never deleted, and edits are constrained to 2--4 lines per heuristic.

It verifies the proposed edited skill that has no memory of the diagnosis, the annotated answer. Re-scoring yields a delta
$\Delta = |\textsc{missed}_{\text{before}}| -
        |\textsc{missed}_{\text{after}}|$
to classify each round as a \emph{clean win} ($\Delta > 0$, no regression), \emph{mixed} ($\Delta > 0$ with regression), \emph{placebo} ($\Delta = 0$), or \emph{reverted} ($\Delta < 0$, edits rolled back). Only the reviewer's verdicts and the verifier's delta feed back into the loop, so the validation set remains usable for evaluation across rounds.

\subsection{Main Agent}
\label{sec:loop}

The main agent owns a meta-skill \texttt{Evolve-skill}  $\mathcal{M}$ whose purpose is to modify the statutes skill and case law skill. Each session runs on one  example $(q, P^\star) \in \mathcal{D}$, yielding predictions $\textsc{Statutes, Case Law} = Predict(q;\, \mathcal{S})$, and computes the gap. A \emph{gap analysis} distils each missed into a candidate \emph{lesson}, and \emph{merged into the existing
framework} via $\mathcal{S}' \gets \textsc{Edit}(\mathcal{S},\, \mathcal{C}^{+})$,
not appended as a per-row entry. The skill therefore grows as a small
consolidating set of heuristics rather than a log with one rule per
training row.

Let $|\mathcal{S}_t|$ denote the size of the skill (in heuristics) after
round $t$. Empirically, $|\mathcal{S}_{t+1}| - |\mathcal{S}_t|$ is large
in early rounds, when whole layers are still underdeveloped, and
approaches zero in the long run as recurring gaps become rarer; later
rounds mostly refine existing heuristics
($\mathcal{S}_{t+1} \approx \textsc{refine}(\mathcal{S}_t)$ rather than
$\mathcal{S}_{t+1} \supsetneq \mathcal{S}_t$), learning from residual
mistakes and occasional human intervention rather than adding fresh
rules.

\textbf{The Complete Loop}

We run the loop over a stratified set of validation and training rows
covering all major Swiss legal domains (constitutional, criminal,
civil, social-insurance, tax, traffic, data-protection, immigration, IP, planning). For each round we log gold count, predicted count, matched/missed/spurious counts, gap categories, the candidate lessons together with reviewer verdicts, and---when applicable---the verifier delta. Aggregate recall is reported per domain and per round so that improvements attributable to a given lesson can be traced back through the log.

A strict no-cheating constraint governs the loop: no specific article number, BGE reference, or expert citation may appear in a lesson.

Every heuristic must describe a factual trigger and a reasoning step, and each learned heuristic must include legal-system rationale. The full procedure is given in
Algorithm~\ref{alg:evolve-loop} (Appendix~\ref{app:algorithms}).

\section{Experiment}
\subsection{Setup}

\textbf{Data Annotation.} We constructed initial data with expert-annotated Swiss Law\citep{fan2025lexam} spanning criminal procedure, social insurance, family law, contract law, and property law. Each row contains a detailed fact pattern and a set of gold-standard citations (statute articles and BGE references) ranging from 10 to 46 citations per query (mean: 23.5). The queries were selected to cover diverse legal domains and procedural postures. We define the desired Skill template in Figure~\ref{fig:topic-template} (Appendix~\ref{app:template}).

\noindent\textbf{Agent Harness.} We implement the self-evolving loop on top of
Claude Code, Anthropic's command-line agent harness, using Claude Opus
4.6 as the underlying model for both the base skill and the
\texttt{evolve-skill} meta-skill.

\subsection{Result}

\textbf{Self-Learnt Statutes Searching Strategy} Table~\ref{tab:performance} shows that the Evolve configuration substantially improves performance over the baseline. True positives increase (11$\rightarrow$19), while false positives (84$\rightarrow$48) and false negatives (31$\rightarrow$23) decrease. Consequently, precision (0.116$\rightarrow$0.284) and recall (0.262$\rightarrow$0.452) both improve, leading to a higher F1 score (0.161$\rightarrow$0.349). Overall, Self-evolved statutes skill achieves a markedly better precision--recall trade-off.

\begin{table}[htbp]
\centering
\caption{Statute Skill performance: baseline vs.\ self-evolved skill.}
\label{tab:performance}
\begin{tabular}{@{}lcc@{}}
\toprule
\textbf{Metric} & \textbf{Base Skill} & \textbf{Evolved Skill} \\
\midrule
TP        & 11  & 19  \\
FP        & 84  & 48  \\
FN        & 31  & 23  \\
Precision & $\frac{11}{95} = 0.116$ & $\frac{19}{67} = 0.284$ \\
Recall    & $\frac{11}{42} = 0.262$ & $\frac{19}{42} = 0.452$ \\
F1(Statutes)        & 0.161 & 0.349 \\
\bottomrule
\end{tabular}
\end{table}

The full self-evolved statute-search skill is given in Appendix~\ref{app:layers} (Box~\ref{box:layers}). 

\textbf{Self-Learned Case Law Searching Strategy}
This is the next phase case laws retrieval given the query, and the output from the last step.

The pipeline enters the citation graph from multiple orthogonal directions. The strategy enumerates roughly fifteen entry points, each addressing one structural property of the corpus, as detailed in Algorithm~\ref{alg:v7-3-21} (Appendix~\ref{app:algorithms}).

\medskip
\noindent Graph indexes are silently capped and topical indexes are blind to applicative and propositional-tag citations; the heterogeneous entry points plus two text-based graph bypasses (anchor-string FTS for incoming edges, regex over Erw\"agungen for outgoing edges) cover the failure modes that any single channel would miss.

\textbf{Performance Gain}

\begin{table}[htbp]
\centering
\caption{Case Law Skill Performance: baseline vs.\ self-evolved skill.}
\label{tab:val001-caselaw}
\begin{tabular}{@{}lcc@{}}
\toprule
\textbf{Metric} & \textbf{Base Skill} & \textbf{Evolved Skill} \\
\midrule
TP        & 4  & 15  \\
FP        & 11 & 27  \\
FN        & 13 & 2   \\
Precision & $\frac{4}{15} = 0.267$ & $\frac{15}{42} = 0.357$ \\
Recall    & $\frac{4}{17} = 0.235$ & $\frac{15}{17} = 0.882$ \\
F1(Case Law)        & 0.250 & 0.508 \\
\bottomrule
\end{tabular}
\end{table}

\section{Conclusion}

We presented \textbf{SELAS}, a self-evolving skill framework in which an LLM
legal agent starts from a base-skill template and a small set of expert-annotated examples, then iteratively diagnoses its own blind spots and rewrites the skill to close them---with a lesson reviewer enforcing non-leakage and a clean-context verifier confirming that gains generalize rather than memorise. On Swiss legal queries spanning criminal procedure, social insurance, family, contract, and property law, the loop nearly doubled statute recall (0.262 $\rightarrow$ 0.452)
and more than doubled F1 (0.161 $\rightarrow$ 0.349) while reducing spurious citations; on case-law retrieval, recall rose from 0.235 to 0.882 through an eleven-phase multi-basin strategy that the agent itself assembled.

The result suggests that the maintenance work that has historically tied legal LLM systems to continuous lawyer-hours can be partially absorbed by the agent itself, provided generalisation is enforced through structural safeguards rather than left to chance. Two limitations frame the next steps: the loop currently learns from a small curated training set rather than open-ended practitioner feedback, and lessons accrue in
a single monolithic skill. Partitioning the skill across legal domains, and exploring online learning from production traffic, are natural directions for future work.

\bibliographystyle{plainnat}
\bibliography{sample}

% =========================================================================
%   APPENDIX
% =========================================================================
\appendix

\section{Skill Template}
\label{app:template}

The base-skill template provided to the agent at the start of training
is shown in Figure~\ref{fig:topic-template}. It defines the desired
output schema---a numbered list of topics, each carrying a layer label,
keywords, and a set of provisions to check---without committing to any
specific reasoning rules. The self-evolving loop fills this template
with content over the course of training; the resulting skill is given
in Appendix~\ref{app:layers}.

\begin{figure}[H]
\centering
\fbox{%
\begin{minipage}{0.92\linewidth}
\textbf{TOPIC LIST (input for Phase 2 sub-agents):}

\vspace{0.5em}

1. [Layer 1] \{TOPIC\_LABEL\} \\
   \textbf{Keywords:} \{keyword1\}, \{keyword2\}, \ldots \\
   \textbf{Key provisions to check:} \{Art.~X BV\}, \{Art.~Y EMRK\}, \ldots

\vspace{0.5em}

2. [Layer 2] \{TOPIC\_LABEL\} \\
   \textbf{Keywords:} \{keyword1\}, \{keyword2\}, \ldots \\
   \textbf{Key provisions to check:} \{Art.~X StPO\}, \ldots

\vspace{0.5em}

3. [Layer 3] \{TOPIC\_LABEL\} \\
   \textbf{Keywords:} \{keyword1\}, \{keyword2\}, \ldots \\
   \textbf{Key provisions to check:} \{Art.~X StPO\}, \ldots

\vspace{0.5em}
\textit{(one entry per independent topic, typically 4--8 topics)}
\end{minipage}}
\caption{Skill template for the topic-list output schema, before
self-evolution.}
\label{fig:topic-template}
\end{figure}

\section{Self-Learnt Statute-Search Skill}
\label{app:layers}

The full text of the self-evolved statute-search skill, referenced from
\S4, is shown in Box~\ref{box:layers}. It distils the four-layer
checklist that the meta-skill assembled over the course of training,
covering constitutional foundations, the procedural challenge
framework, substantive conditions, and practical consequences.

\begin{mdframed}[style=layerbox]
\refstepcounter{figure}\label{box:layers}%
\noindent\textbf{Box~\thefigure: Self-evolved statute-search skill}\par
\medskip
\noindent\textbf{LAYER 1 --- Constitutional \& Convention Foundations (BV, EMRK, UNO-Pakt II)}

\vspace{0.75em}

\noindent\textbf{LAYER 2 --- Procedural Challenge Framework (How decided? How appealed?)}

\vspace{0.5em}

Decompose the full appeal admissibility chain as separate sub-topics:
remedy type $\rightarrow$ standing $\rightarrow$ formal requirements $\rightarrow$ deadline commencement $\rightarrow$
deadline length $\rightarrow$ written/oral procedure $\rightarrow$ competent court (incl.\ organizational law like StBOG or cantonal GOG) $\rightarrow$ further appeal to \textit{BGer} (+ subsidiary constitutional complaint as fallback).

\vspace{0.5em}

For the BGer appeal, always list individually: admissibility by subject matter, appeal deadline, and the BGer's decision powers (reform vs.\ remand). Do not use ``ff.'' references --- list each provision separately.

\vspace{0.5em}

When cross-border elements are present, add IPRG topics: applicable law, jurisdiction, recognition of foreign evidence/decisions, AND provisional measures in international cases.

\vspace{0.75em}

\noindent\textbf{LAYER 3 --- Substantive Conditions (The legal test)}

\vspace{0.5em}

For social insurance: first identify the insurance branch, then prompt for (a)~the scope provision linking the specific law to ATSG, (b)~ATSG general definitions, (c)~the specific law's benefit conditions, and (d)~the full entitlement chain: coverage $\rightarrow$ definition $\rightarrow$ waiting period $\rightarrow$ temporal conditions $\rightarrow$ specific benefits $\rightarrow$ full catalogue of measures.

\vspace{0.5em}

For criminal law: when the accused holds public office, check whether the offence has a specific public-official variant (Amtsdelikte chapter) distinct from the private-sector equivalent. Always prompt for the statutory definition of ``public official'' and for each participation form (complicity, instigation) alongside the main offence.

\vspace{0.75em}

\noindent\textbf{LAYER 4 --- Practical Consequences (Costs, legal aid, enforcement)}

\vspace{0.5em}

Decompose costs into: definition $\rightarrow$ allocation $\rightarrow$ distribution.

\vspace{0.5em}

Decompose legal aid into: appointment $\rightarrow$ compensation $\rightarrow$ appeal of compensation $\rightarrow$ repayment obligation.

\vspace{0.5em}

When the fact pattern involves a victim, add victim-related obligations: notification duties, Privatkl\"agerschaft rights, OHG/LAVI entitlements.
\end{mdframed}

It distills a four-layer statute-search into an exhaustive  checklist. Layer 1 anchors the query in BV (Bundesverfassung --- Swiss Federal Constitution), EMRK (Europ\"aische Menschenrechtskonvention --- European Convention on Human Rights) and UNO-Pakt II (ICCPR --- UN Covenant on Civil and Political Rights) foundations. Layer 2 forces a granular appeal chain --- remedy, standing, form, deadline-start, deadline-length, written/oral mode, competent court (incl. StBOG, the federal Strafbeh\"ordenorganisationsgesetz, and cantonal GOG, Gerichtsorganisationsgesetze), further appeal to the BGer(Bundesgericht --- Federal Supreme Court) with its reform-versus-remand powers, plus IPRG(Internationales Privatrecht --- Private International Law Act) topics when cross-border. Layer 3 mandates branch-specific tests: social-insurance entitlement chains via ATSG (Allgemeiner Teil des Sozialversicherungsrechts --- general social-insurance act) scope provisions, criminal Amtsdelikte (public-official offences) variants and participation forms. Layer 4 decomposes costs(definition $\rightarrow$ allocation $\rightarrow$ distribution), legal aid(appointment $\rightarrow$ compensation $\rightarrow$ appeal $\rightarrow$ repayment), and victim duties references with individually listed provisions.

\section{Self-Learned Case Law Searching Skill}
\label{app:algorithms}

This appendix gives the full pseudocode for the two procedures referenced
from the main text: the self-evolving skill refinement loop
(Algorithm~\ref{alg:evolve-loop}, referenced in
\S\ref{sec:loop}) and the multi-basin case-law retrieval strategy
(Algorithm~\ref{alg:v7-3-21}, referenced in \S4).

\begin{breakablealgorithm}
\caption{Self-Evolving Skill Refinement Loop}
\label{alg:evolve-loop}
\begin{algorithmic}[1]
\Require Training set $\mathcal{D} = \{(q_i,\, P_i^\star)\}_{i=1}^{N}$
         where $P_i^\star = \{\tau = \langle \ell, k, S, C \rangle\}$;
         base skill $\mathcal{S}$;
         progress log $\mathcal{L}$
\Ensure Updated base skill $\mathcal{S}'$ and refreshed log $\mathcal{L}'$
\While{$\exists$ unprocessed row in $\mathcal{L}$}
  \State \textbf{Select} next unprocessed row $r \in \mathcal{L}$
  \State \textbf{Extract} query $q$ and expert topic list $P^\star$ from $r$
  \Statex \textit{// Execute base skill in sandbox}
  \State $\hat{P} \gets \textsc{Decompose}(q;\, \mathcal{S})$
    \Comment{returns topics $\langle \ell, k, S, C \rangle$}
  \State \textbf{Parse} predicted topics $\hat{P}$ from sub-agent output
  \Statex \textit{// Compare with hierarchical matching}
  \LongState{$(\textsc{matched}, \textsc{missed}, \textsc{spurious}) \gets$ $\textsc{Match}(\hat{P},\, P^\star)$}
    \Comment{statutes by article (tolerate Absatz/litera); cases by docket}
  \Statex \textit{// Diagnose top-$k$ missed citations}
  \ForAll{$x \in \textsc{TopK}(\textsc{missed},\, k{=}5)$}
    \If{$x$ is a statute}
      \LongState{$d_x \gets \textsc{Query}(x;$ $\texttt{get\_doctrine},$ $\texttt{get\_law})$}
    \Else
      \State $d_x \gets \textsc{Query}(x;\, \texttt{get\_case\_brief})$
    \EndIf
  \EndFor
  \Statex \textit{// Classify each gap}
  \ForAll{$x \in \textsc{missed}$}
    \LongState{$g_x \gets \textsc{Classify}(x,\, d_x) \in \{$ \textsc{trigger}, \textsc{layer}, \textsc{vocab}, \textsc{heuristic} $\}$}
  \EndFor
  \Statex \textit{// Distill generalizable lessons}
  \LongState{$\mathcal{C} \gets \textsc{Distill}(\{(x,\, d_x,\, g_x)\})$}
    \Comment{factual trigger + reasoning step; no article or docket numbers}
  \Statex \textit{// Reviewer + verifier gate}
  \State $\mathcal{C}^{+} \gets \textsc{Review}(\mathcal{C})$
    \Comment{drop leakage / non-generalisable}
  \If{$\mathcal{C}^{+} \neq \emptyset$}
    \LongState{$\mathcal{S}' \gets \textsc{Edit}(\mathcal{S},\, \mathcal{C}^{+})$}
      \Comment{enrich layers, append heuristics, extend vocab}
    \LongState{$\Delta \gets \textsc{Verify}(\mathcal{S}',\, q,\, P^\star)$}
      \Comment{clean-context re-run on the same row}
    \If{$\Delta > 0$}
      \State $\mathcal{S} \gets \mathcal{S}'$
        \Comment{accept edit}
    \Else
      \State \textbf{rollback}: $\mathcal{S}$ unchanged
    \EndIf
  \EndIf
  \State \textbf{Log} metrics, candidates, verdicts, and $\Delta$ to $\mathcal{L}$
\EndWhile
\State \Return $(\mathcal{S},\, \mathcal{L})$
\end{algorithmic}
\end{breakablealgorithm}

\begin{breakablealgorithm}
\caption{Multi-Basin Retrieval Strategy}
\label{alg:v7-3-21}
\begin{algorithmic}[1]
\Require Swiss-law query $Q$
\Ensure Tables \textsc{Statutes}, \textsc{Cases}
\Statex \textbf{// Phase 0 --- Query decomposition (per-query)}
\LongState{$(\mathit{LEGAL\_FIELD},$ $\mathit{CORE\_STATUTES},$ $\mathit{ISSUE\_CLUSTERS},$ $\mathit{DOCTRINAL\_PHRASES},$ $\mathit{CORE\_NAMED},$ $\mathit{FACT\_FEATURES})$ $\gets \textsc{Decompose}(Q)$}
\ForAll{fact predicate $p$ in $Q$}
  \If{$\exists$ Swiss article $A$ specifically triggered by $p$}
    \State $\mathit{CORE\_STATUTES} \gets \mathit{CORE\_STATUTES} \cup \{A\}$
  \EndIf
\EndFor
\Statex \textbf{// Phase 0b --- Ritual-companion statute overlay (field-level)}
\LongState{$\mathit{RITUAL\_COMPANIONS} \gets$ $\textsc{RitualStatutes}(\mathit{LEGAL\_FIELD})$}
\LongState{$\mathit{ENFORCEMENT\_BASIN} \gets$ $\textsc{EnforcementArticles}(\mathit{LEGAL\_FIELD})$}
\LongState{$\mathit{ADJACENT\_BASINS} \gets \mathit{ADJACENT\_BASINS}$ ${} \cup \mathit{ENFORCEMENT\_BASIN}$}
\Statex \textbf{// Phase 0c --- Ritual case-law overlay K1 (field-level)}
\LongState{$K_1 \gets \textsc{RitualCaseLaw}(\mathit{LEGAL\_FIELD})$ \Comment{cross-axis BGEs every practitioner cites}}
\Statex \textbf{// Phase 1 --- Statute layer}
\LongState{$S_1 \gets \bigcup_{A \in S'} \textsc{FetchHeadingText}(A),$ where $S' = \mathit{CORE\_STATUTES} \cup \mathit{RITUAL\_COMPANIONS}$}
\Statex \textbf{// Phase 2 --- Entry point \#1: leading-cases fan-out}
\LongState{$L_1 \gets \bigcup_{A \in \mathit{CORE\_STATUTES}}$ $\textsc{LeadingCases}(A)$}
\Statex \textbf{// Phase 3 --- Entry point \#2: fact-keyword FTS (F1) with overlays}
\State $F_1 \gets \emptyset$
\ForAll{cluster $c \in \mathit{ISSUE\_CLUSTERS}$ and language $\ell \in \{\text{DE},\text{FR},\text{IT}\}$}
  \State $F_1 \gets F_1 \cup \textsc{ColumnScopedFTS}(\textsc{TermsOf}(c,\ell))$
  \State $F_1 \gets F_1 \cup \textsc{SiblingPatternProbes}(c)$
  \State $F_1 \gets F_1 \cup \textsc{AlternativeDogmaticLabelProbes}(c)$
  \ForAll{feature $f \in \mathit{FACT\_FEATURES}(c)$}
    \State $F_1 \gets F_1 \cup \textsc{FactFeatureProbe}(c,f)$
  \EndFor
\EndFor
\Statex \textbf{// Phase 3b/3c --- conjunction probes}
\LongState{$F_2 \gets \textsc{TripleConjFTS}(\mathit{FACT\_FEATURES}$ ${} \times \mathit{CORE\_NAMED} \times \mathit{DOCTRINAL\_PHRASES})$}
\LongState{$F_3 \gets \textsc{RegesteConjProbe}(\mathit{CONSTITUTIONAL\_TAGS},$ $\mathit{LEGAL\_FIELD})$}
\Statex \textbf{// Phase 4 --- Entry point \#3: cross-bucket seed miner}
\LongState{$B_{1\text{--}3} \gets \textsc{SeedMine}(\mathit{CORE\_STATUTES})$ ${} \cup \textsc{SeedMineRecent}(\text{12 months})$}
\Statex \textbf{// Phase 4b --- Entry point \#4: FTS rescue layer (orphan reach)}
\LongState{$R_{1\text{--}3} \gets \bigcup_{A \in S} \textsc{StatuteAnchoredFTS}(A),$ where $S = \mathit{CORE\_STATUTES} \cup \mathit{RITUAL\_COMPANIONS} \cup \mathit{ENFORCEMENT\_BASIN}$}
\Statex \textbf{// Phase 4c --- Entry point \#5: hybrid cascade}
\LongState{$\mathit{ANCHORS} \gets \{d :$ $\textsc{rank}_{L_1}(d) \le 5 \lor \textsc{confirms}(d) \ge 2\}$}
\LongState{$C_{\text{out}} \gets \bigcup_{a \in \mathit{ANCHORS}}$ $\textsc{FindCitations}(a,\text{outgoing})$}
\LongState{$C_{3} \gets C_{\text{out}}$ ${} \cup \textsc{FieldScopedFTSRecent}(\mathit{LEGAL\_FIELD})$}
\Statex \textbf{// Phase 4e --- anchor-citation FTS bypass}
\State $B_{5} \gets \bigcup_{a \in \mathit{ANCHORS}} \textsc{AnchorFTS}(a)$
\Statex \textbf{// Phase 4f / 4g / 4h --- fact- and doctrinal-axis anchor walks}
\LongState{$\mathit{FACT\_ANCHORS} \gets$ $\textsc{TopK}(F_1 \cup F_2,\, k{=}3)$}
\LongState{$B_{6} \gets \bigcup_{a \in \mathit{FACT\_ANCHORS}}$ $\textsc{FindCitations}(a,\text{outgoing})$}
\LongState{$B_{7} \gets \bigcup_{a \in \mathit{FACT\_ANCHORS}} \textsc{ParseErw\"agungenCites}(a)$ \Comment{regex + cite() confirm}}
\LongState{$\mathit{DOC\_ANCHORS} \gets \{\text{BGE } d :$ $|\textsc{regeste}(d) \cap \mathit{DOCTRINAL\_PHRASES}| \ge 2,$ $d \notin L_1\}$}
\LongState{$B_{8} \gets \bigcup_{a \in \mathit{DOC\_ANCHORS}}$ $\textsc{ParseErw\"agungenCites}(a)$}
\Statex \textbf{// Phase 4d --- precision pass: confidence-tiered scoring}
\LongState{$\mathcal{C} \gets L_1 \cup F_1 \cup F_2 \cup F_3 \cup B_{1\text{--}3}$ ${} \cup R_{1\text{--}3} \cup C_{3} \cup B_{5} \cup B_{6} \cup B_{7} \cup B_{8} \cup K_1$}
\ForAll{$d \in \mathcal{C}$}
  \State $\textsc{tier}(d) \gets \textsc{Score}(\textsc{cite\_at\_named}(d),$
  \State \hspace{3em} $\textsc{distinctEntryPoints}(d))$
\EndFor
\Statex \textbf{// Phase 5 --- merge \& verify}
\State $\mathcal{C} \gets \textsc{Dedupe}(\mathcal{C})$
\State $\mathcal{C} \gets \{d \in \mathcal{C} : \textsc{Cite}(d) = \mathit{ok}\}$
\Statex \textbf{// Phase 6 --- output (compliance: all slot articles must appear)}
\LongState{\textsc{Statutes} $\gets$ table over $\mathit{CORE\_STATUTES} \cup \mathit{RITUAL\_COMPANIONS}$ ${} \cup \mathit{ADJACENT\_BASINS}$}
\State \textsc{Cases} $\gets$ table over $\mathcal{C}$ ordered by $\textsc{tier}$
\State \Return $(\textsc{Statutes},\, \textsc{Cases})$
\end{algorithmic}
\end{breakablealgorithm}

The codes group entry points by retrieval primitive: \textbf{L} for \emph{leading-case lookups} keyed on a statute, \textbf{F} for
\emph{full-text} probes keyed on facts or article-fact-test
combinations, \textbf{R} for \emph{regeste} (the official headnote)
probes used to rescue orphan or cross-field decisions, and \textbf{B}
for \emph{bridging walks} that step from a seed decision along incoming or outgoing citation edges. The trailing digit numbers the variants within each family.

\textbf{Multi-Basin Retrieval (Algorithm~\ref{alg:v7-3-21}).}
The pipeline groups eleven phases into five functional stages.

{\sloppy
  \begin{description}[leftmargin=0pt, labelindent=0pt, itemindent=0pt, labelsep=0em]
    \item[Decomposition (Phases 0, 0b, 0c).]
    Extract \textsc{LEGAL\_FIELD}, \textsc{CORE\_STATUTES},
\textsc{ISSUE\_CLUSTERS}, \textsc{DOCTRINAL\_PHRASES},
and \textsc{FACT\_FEATURES} from the query, then add field-level overlays:
ritual statutes (procedural, cost, appeal-route articles every judgment cites)
and ritual case-law~$K_1$ (cross-axis BGEs every practitioner cites).

    \item[Statute and leading-case anchors (Phases 1--2).] Fetch text for every core and ritual article ($S_1$); retrieve in-degree-ranked authorities per article ($L_1$).

    \item[Full-text probes (Phases 3, 3b, 3c).] Column-scoped fact-keyword FTS in DE/FR/IT with sibling-pattern, alternative-label, and fact-feature overlays ($F_1$); triple-conjunction
      $\textsc{FACT}\!\times\!\textsc{ARTICLE}\!\times\!\textsc{DOCTRINE}$ for applikative dockets in non-primary languages ($F_2$);
      regeste-only constitutional conjunction for cross-field
      propositional-tag BGEs ($F_3$).

    \item[Graph and anchor walks (Phases 4, 4b-4h).] Seed mining and orphan-rescue FTS reach zero-in-degree decisions($B_{1\text{--}3}$, $R_{1\text{--}3}$). High confidence anchor cascade-out ($C_3$) and docket-string FTS ($B_5$) bypass the incoming-edge cap. Fact-pattern and doctrinal-axis BGE anchors are walked via outgoing graph ($B_6$) and via regex over their Erw\"agungen plus \texttt{cite()} confirmation($B_7$, $B_8$), bypassing the outgoing-edge cap.

    \item[Scoring, verification, output (Phases 4d, 5, 6).] Score every candidate by named-article hits and distinct entry-point count, assign Tier~A/B/C, deduplicate, drop any decision failing \texttt{cite()} verification, and emit confidence-tiered \textsc{Statutes} and \textsc{Cases} tables.
  \end{description}
}

\end{document}